\documentclass[a4paper,twoside]{article}

\usepackage{epsfig}
\usepackage{subcaption}
\usepackage{calc}
\usepackage{amssymb}
\usepackage{amstext}
\usepackage{amsmath}
\usepackage{amsthm}
\usepackage{multicol}
\usepackage{pslatex}
\usepackage{apalike}
\usepackage{algorithm2e}
\usepackage[bottom]{footmisc}
\usepackage{graphicx}
\usepackage{booktabs}
\usepackage{array}
\usepackage{textcomp}
\usepackage{url}
\usepackage{SCITEPRESS}     

\newcommand{\NoAug}{No-aug}
\newcommand{\HFlip}{LR-flip}
\newcommand{\VFlip}{UD-flip}
\newcommand{\InPlaneRot}{Rotate-180}
\newcommand{\RotCont}{Rotate-random}
\newcommand{\ReprojHalf}{Tilt-180}
\newcommand{\RotReproj}{Tilt-random}
\newcommand{\InPlaneRotS}{Rotate-180}
\newcommand{\RotContS}{Rotate-random}
\newcommand{\ReprojHalfS}{Tilt-180}
\newcommand{\RotReprojS}{Tilt-random}

\begin{document}

\title{Breaking into 3D: Upside-Down Augmentation Cuts Monocular Lifting Error on Breakdance Inversions by About 30 Percent}

\author{\authorname{Ryo Sakuma and Shinnosuke Ishikawa}
\affiliation{Graduate School of Artificial Intelligence and Science, Rikkyo University, Tokyo, Japan}
\email{25vr048x@rikkyo.ac.jp, shinnosuke-ishikawa@rikkyo.ac.jp}
}

\keywords{3D Human Pose Estimation, Monocular 2D-to-3D Lifting, Data Augmentation, Multi-View Capture, Breakdance, Inverted Poses.}

\abstract{Monocular 2D-to-3D lifters fail on inverted breaking poses, which public 3D training data almost never contain. Turning training poses upside down supplies inversions but yields physically implausible motion, and whether this helps on real breaking had not been verified. We built an evaluation dataset rich in real inversions, with reference 3D triangulated from three synchronized smartphones for two dancers, and an evaluation protocol that uses detected 2D input and a second reference excluding the input camera. With one lifter fine-tuned on AIST++ and AthletePose3D, all five augmentations that create inversions reduced inverted-pose error by about 30\% for these two dancers, one of whom contributes 95\% of the scored inverted frames, and raised front/back accuracy from 61.5\% to 77--81\%, whereas a left--right flip did not. A blinded qualitative check on 40 further dancers from BRACE pointed in the same direction for all five. In exploratory analyses, random tilts toward or away from the camera were weaker on nearly upside-down poses, and on the brief inversions of AIST++ the verdict on the upside-down flip reversed.}

\makeatletter
\g@addto@macro\@abstract{\par\vspace{10pt}{\centering\includegraphics[width=\textwidth]{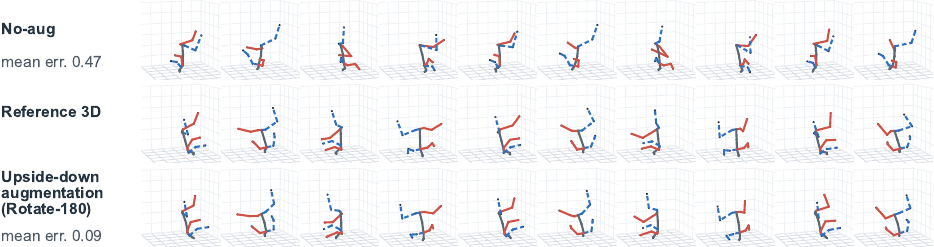}\par}\vspace{2pt}\captionof{figure}{A headspin from our data lifted from detected 2D without augmentation (top) and with upside-down augmentation (Rotate-180, bottom); middle: reference 3D. Ten frames every 0.16~s, viewed from the side and slightly toward the camera (dashed lines: left side); each frame is pelvis-centred with its lowest joint on the floor. Errors are means over these frames in body units (0.1 is about 55\,mm). The clip is the inverted segment on which the augmented model (seed 0) has the lowest error and is shown as an illustration; Section~\ref{sec:results} gives averages.}\label{fig:teaser}}
\makeatother

\onecolumn \maketitle \normalsize \setcounter{footnote}{0} \vfill

\section{\uppercase{Introduction}}
\label{sec:intro}

\noindent In breaking, which became an Olympic event in 2024, inverted poses supported by the hands or head (freezes, windmills, headspins) are the core of the vocabulary.\footnote{All sections contain text drafted or revised with Claude \cite{anthropic2026claude}; see Acknowledgements.} 3D motion recovered from video would support move analysis and motion generation, and could give dancers a new view of their own movement.

Monocular 2D-to-3D lifters trained on everyday motion \cite{martinez2017simple,pavllo2019videopose3d,zhu2023motionbert}, however, break down on upside-down people. A simple baseline returns an average upright pose for inverted people even when the 2D input is correct \cite{martinez2017simple}, and handstands and gymnastics were left as future work in early unsupervised lifting \cite{drover2018can}. Later work reported roughly doubled monocular error on difficult fitness motions including mule kicks, which kick up into a brief handstand \cite{fieraru2026fit3d}, and large errors on athletic motion even from ground-truth 2D \cite{athletepose3d2025}. How accurately breaking can be reconstructed in 3D from video has, to our knowledge, not been verified.

A likely cause is the lack of inverted poses in training data. In the public data we fine-tune on, the nine non-breaking genres of AIST++ \cite{li2021aist} and all of AthletePose3D \cite{athletepose3d2025}, only about 0.03\% of frames are inverted, and even the breaking part of AIST++ has only about 11~s of mostly brief inversions. Inverted training poses can instead be obtained by turning existing upright poses upside down, which we call \emph{upside-down augmentation}. Such samples keep every joint angle and bone length but are implausible as whole-body motion: an upside-down walker has no support and moves against gravity, and a vertically flipped 2D image is not even a valid perspective view (Section~\ref{sec:produce}). Previous augmentation has instead aimed at realistic samples: unsupervised lifting limits how far the viewpoint moves in elevation \cite{drover2018can}, PoseAug keeps augmented poses plausible with discriminators \cite{gong2021poseaug}, and an evaluation without inversions found augmented handstands useless \cite{kim2024augdata}. We therefore ask: \emph{does upside-down augmentation, although it produces motion that is impossible in reality, improve 3D lifting of real breaking inversions from detected 2D; does the way of inverting matter; and can existing 3D data, whose inversions are few and brief, answer these questions for breaking?}

Answering them requires (i) real footage rich in inversions; (ii) a reference 3D whose triangulation does not use the 2D given to the lifter, so that input errors cannot enter it directly; and (iii) 2D detected from the video by an off-the-shelf estimator, as in real use, rather than projected from the reference. The closest work \cite{rotequiv2026} showed on a real handstand and a real cartwheel that in-image rotation helps, but fed a single-frame lifter ground-truth 2D because its 2D detector failed on the inverted person.

\begin{figure*}[t]
  \centering
  \includegraphics[width=\textwidth]{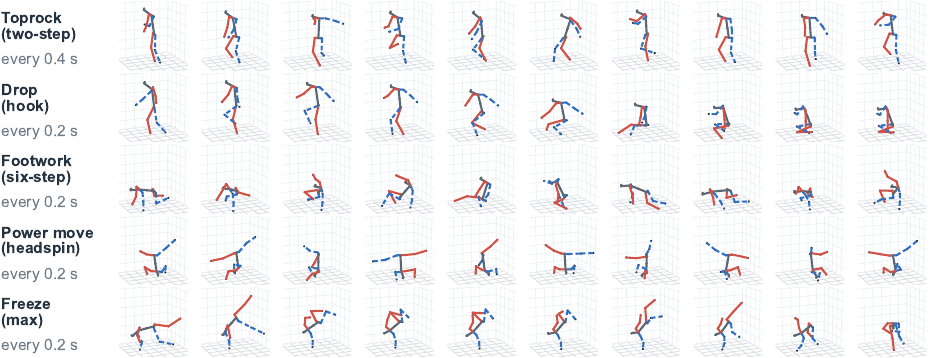}
  \caption{Move types in our data. Reference 3D (GT-3) of one take per type, ten scenes from left to right (toprock every 0.4~s, the others every 0.2~s). Each scene is pelvis-centred with its lowest joint on the floor, so jump height and travel are not shown; grid: floor and walls; dashed lines: left side.}
  \label{fig:moves}
\end{figure*}

We captured breaking with three smartphones, triangulated reference 3D, and built a second reference from the two cameras other than the input camera. With one lifter \cite{zhu2023motionbert} fine-tuned on two public datasets, we vary only the augmentation and evaluate on detected 2D (Figure~\ref{fig:teaser}; Figure~\ref{fig:moves} shows the move types). For our two dancers, all five augmentations that create inversions reduce inverted-pose error by about 27--39\%, whereas a left--right flip, which creates none, does not; a blinded qualitative check on 40 further dancers from BRACE \cite{moltisanti2022brace} points in the same direction. Differences among the five are small overall; in exploratory analyses they appear on nearly upside-down poses, where random tilts toward or away from the camera are weaker. On AIST++, whose usable inversions are brief, the verdict on the upside-down flip reverses.

Our contributions are: (1) an evaluation dataset of real breaking inversions with multi-view smartphone reference 3D (two dancers, 40 takes, 2,688 inverted instants or about 108~s) and an evaluation protocol that uses detected 2D and a reference excluding the input camera, released for non-commercial research at \url{https://github.com/RyoSakuma-Sally/breaking-into-3d}; (2) a controlled comparison of seven training conditions showing that implausible upside-down samples help on real breaking inversions, with the same direction on 40 further dancers in a qualitative check; (3) evidence that the inversions of AIST++ do not represent breaking inversions. The augmentations themselves are not new: Rotate-random is the augmentation of \cite{rotequiv2026}, and the tilts extend the re-projection of \cite{drover2018can,gong2021poseaug} to inversions.

\section{\uppercase{Related Work}}
\label{sec:related}

\noindent\textbf{Lifting and augmentation.} Lifting evolved from fully connected networks \cite{martinez2017simple} through temporal convolutions \cite{pavllo2019videopose3d} to large pre-trained transformers \cite{zhu2023motionbert}, mostly trained and evaluated on everyday motion such as Human3.6M \cite{ionescu2014human36m}. Rotating 3D poses and re-projecting them was introduced for unsupervised lifting \cite{drover2018can,chen2019unsupervised} and optimized as augmentation by PoseAug \cite{gong2021poseaug}; the former limit elevation changes to about 20 degrees, and the latter keeps augmented poses plausible with discriminators. ElePose \cite{wandt2022elepose} showed that error grows when the sampled elevations do not match the real ones. Viewpoint bias can be measured in body-centred coordinates \cite{wang2020viewpoint}, which we use to compare the elevations each augmentation produces. In-image rotation \cite{rotequiv2026} reduces error on rotated poses and helps on a real handstand and cartwheel evaluated with ground-truth 2D. Augmentations that synthesize new configurations, by recombining joints \cite{li2020evoskeleton} or by generating poses and sequences with a kinematic model \cite{huang2022dhaug}, report no results on inversions.

\noindent\textbf{Depth ambiguity.} A typical failure of monocular lifting is a mirror flip along the viewing direction \cite{drover2018can,chen2019unsupervised}. The ambiguity lies mainly in the depth order of joints \cite{pavlakos2018ordinal}, and 3D estimates can be evaluated by pairwise depth-order correctness \cite{ronchi2018relative}; our front/back accuracy applies the latter to each joint relative to the pelvis.

\noindent\textbf{Data with inversions.} A few 3D datasets include inverted poses: static yoga \cite{li2022yoga3d,tripathi2023ipman}, fitness mule kicks \cite{fieraru2026fit3d}, and in-the-wild handstands and cartwheels \cite{kaufmann2023emdb}. Pseudo-labels from internet video \cite{liao2024hardmo,peng2026hardmopp,zhang2025motionxpp} include dance, martial arts and handstands but have not been validated against independently measured 3D on these motions. AIST++ \cite{li2021aist} has 3D with few, brief inversions, AthletePose3D \cite{athletepose3d2025} almost none, and BRACE \cite{moltisanti2022brace} offers 2D only. Multi-view triangulation has provided references in trampolining \cite{droletroy2026trampoline} and SportsPose \cite{ingwersen2023sportspose}, and synthetic data target rare views \cite{rareviews2023}. Methods learning 3D motion from 2D only \cite{kapon2024mas,li2025mvlift,mann2026videomdm,li2026anylift} do not report results on inverted, hand-supported motion against reference 3D.

\noindent\textbf{Gap.} Existing data that cover breaking provide 2D only \cite{moltisanti2022brace}, pseudo-3D without independent validation \cite{liao2024hardmo}, or multi-view 3D checked only by reprojection onto the detections used to build it \cite{li2021aist}, and the closest augmentation study used ground-truth 2D on two sequences \cite{rotequiv2026}. How accurately inverted breaking can be lifted from video, and whether upside-down augmentation helps, has therefore not been verified. If it can be, abundant ordinary breaking video becomes a source of 3D for move analysis and for training motion generators, which now lack inversions.

\section{\uppercase{Augmentations Compared}}
\label{sec:aug}

\subsection{Normalization}
\noindent Input 2D is first made relative to the pelvis in each frame and divided by the median root-mean-square pelvis-to-joint distance in 2D over the take (per input camera; over the clip for training data). It is then normalized per segment (243 frames at test time; the 81-frame window in training): the centre $\mathbf{c}$ of the bounding box of all joints over the segment is subtracted and the result divided by half its longer side $s$, i.e., $\hat{\mathbf{u}}_{t,j}=(\mathbf{u}_{t,j}-\mathbf{c})/s$ with one $s$ per segment. The confidence channel is fixed to 1. This is the crop normalization of the lifter's official code \cite{zhu2023motionbert}, which keeps fine-tuning inputs in the distribution of the pre-trained weights. Removing global position, which one camera cannot determine, and body size, which differs between dancers, makes the error reflect body configuration only, which is what fails on inverted poses. Errors are reported in \emph{body units}: for each take, the median over frames of the root-mean-square pelvis-to-joint distance $b$ of the reference 3D is 1 (median over takes 0.55\,m, range 0.48--0.64\,m, so 0.1 is about 55\,mm). With reference joints $\mathbf{X}_j$ in metres, the target is $\mathbf{y}_j=(\mathbf{X}_j-\mathbf{X}_{\mathrm{pelvis}})/(b\,s)$, the network outputs pelvis-relative $\hat{\mathbf{y}}_j$ in the same units, and the error of a frame, $s\,\frac{1}{17}\sum_j\|\hat{\mathbf{y}}_j-\mathbf{y}_j\|$, is in body units. The scale $s$ comes from the input 2D only; the reference enters only through the target and $b$.

\subsection{The Seven Conditions}
\begin{figure*}[t]
  \centering
  \includegraphics[width=0.7\textwidth]{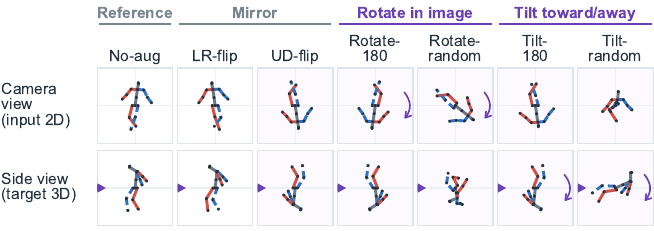}
  \caption{The compared conditions applied to the same real upright pose. Top: camera view (2D input); bottom: side view (3D target; triangle: camera). Red solid lines: right side; blue dashed lines: left side. The two random conditions are drawn with one example angle.}
  \label{fig:conditions}
\end{figure*}

\noindent Figure~\ref{fig:conditions} shows the conditions. Only the training data differ; the model, training length and random seeds are fixed, and each augmentation is applied to a training window with probability 0.5, the same rate as the lifter's official left--right flip \cite{zhu2023motionbert}. The four rotation conditions combine two questions: how to rotate and by how much. \emph{Rotate in image} rotates the 2D and the 3D $x,y$ about the optical axis by the same angle and keeps $z$, like turning a photograph on a table; the body's appearance does not change. \emph{Tilt toward or away from the camera} rotates the 3D body about the camera's horizontal axis through the pelvis and re-projects it with the same camera (Section~\ref{sec:reproj}), which changes how the body appears. Each is used with 180 degrees only or with random angles (in-image: $\theta\sim\mathcal{U}[0^\circ,360^\circ)$; tilt: Section~\ref{sec:reproj}). \HFlip{} negates $x$ and swaps left and right joints, creating no inversion. \VFlip{} maps 2D $(x,y)\mapsto(x,-y)$ and 3D $(x,y,z)\mapsto(x,-y,-z)$; its 3D has the same shape as that of \ReprojHalf{}, but its 2D is a mirror image instead of a re-projection, which also changes the normalization scale $s$ and thus the size of the 3D target.

\subsection{Tilting toward or away from the Camera}
\label{sec:reproj}
\noindent Tilting creates a plausible pose together with its actual appearance. We (1) undo the normalization to obtain camera-coordinate 3D, using the pelvis position and scale stored for each training window; (2) rotate the body by $\theta$ about the camera's horizontal axis through the pelvis, with $|\theta|\sim\mathcal{U}(30^\circ,180^\circ)$ and a random sign for \RotReproj{} (a range set at design time and not tuned) and $\theta=180^\circ$ for \ReprojHalf{}; (3) re-project with the camera intrinsics,
\begin{equation}
  u = f_x \frac{x}{z} + c_x, \qquad v = f_y \frac{y}{z} + c_y;
  \label{eq:proj}
\end{equation}
and (4) re-normalize as before and add noise of the same size as in the training 2D ($\sigma=0.01$). In both tilt conditions, the 2D of every training window, tilted or not, is re-projected in this way; a control trained with re-projection but no tilting differs from \NoAug{} by at most 0.001 in error and 0.1 points in front/back accuracy.

\subsection{What Each Augmentation Produces}
\label{sec:produce}
\noindent Let the pelvis be at $\mathbf{r}=(X_r,Y_r,Z_r)$ in camera coordinates and joint $j$ at $\mathbf{p}_j=(x_j,y_j,z_j)$ relative to it. A 180-degree tilt through the pelvis moves the joint to $(X_r+x_j,\,Y_r-y_j,\,Z_r-z_j)$. Under weak perspective, with all joints at depth $Z_r$, its image equals the original image mirrored about the horizontal line through the projected pelvis, so the \VFlip{} pair is a valid weak-perspective pair. Under perspective projection (Eq.~\ref{eq:proj}), however, the magnification of joint $j$ changes from $Z_r/(Z_r+z_j)$ to $Z_r/(Z_r-z_j)$, differently for each joint, which no 2D mirror reproduces. Re-projecting each pair's 3D with the real camera on 210 AthletePose3D windows, the 2D mismatch is 0.144 for \VFlip{} pairs, against 0.039, the measurement floor, for unaugmented and \HFlip{} pairs.

\InPlaneRot{} and \ReprojHalf{} produce exact 180-degree inversions. \RotCont{} spreads angles within the image (about 11\% of rotated windows lie within 20 degrees of 180), and \RotReproj{} spreads tilts over 30--180 degrees (about 13\% of tilted windows at 160 degrees or more). We define the camera elevation relative to the body as the angle between the pelvis-to-camera direction and the plane perpendicular to the torso \cite{wang2020viewpoint}; 0 degrees views the body from the side of the torso, and 90 degrees from the head or feet. In-image rotation leaves this elevation unchanged; only tilting changes it. With \RotReproj{}, 57.7\% of the frames in tilted windows have elevations above 45 degrees, compared with 0.6\% in the unaugmented training data, 17.2\% for real inversions and 6.5\% for real non-inverted poses (exploratory).

\section{\uppercase{Data}}
\label{sec:data}

\subsection{Training Data}
\label{sec:traindata}
\noindent We use, without selection, all nine non-breaking genres of AIST++ \cite{li2021aist} (71,919 windows, 1,218 sequences, 27 dancers, 9 cameras; breaking is excluded because it is the evaluation genre) and all events of AthletePose3D \cite{athletepose3d2025} (figure skating and athletics, 4,332 windows; running sequences are too short for 81-frame windows). The total is 76,251 windows of 81 frames with a stride of 40 (94.3\% AIST++), without rebalancing; using both datasets in full avoids choosing a subset that could favour one augmentation. Training 2D is the projection of the 3D into each camera plus noise ($\sigma=0.01$). The starting weights were pre-trained on Human3.6M and AMASS \cite{mahmood2019amass} 3D \cite{zhu2023motionbert}. We do not add Fit3D \cite{fieraru2026fit3d} or EMDB \cite{kaufmann2023emdb}: our evaluation targets sustained acrobatic inversions as in breaking, whereas their inversions occur mainly in brief kick-ups into a handstand (mule kicks, one of 47 exercises in Fit3D) and in one participant's handstand and cartwheel sequences (EMDB; these sequences are about 2\% of its frames). Neither therefore provides a matched upper bound for breaking, and fine-tuning contains only the few real inversions of AIST++ and AthletePose3D (about 0.03\% of frames), which measures how far augmentation alone goes.

\subsection{Real Multi-View Capture}
\label{sec:capture}
\noindent Two dancers performed 40 takes (about 17 minutes) covering the three main elements of breaking in BRACE \cite{moltisanti2022brace}, namely toprock, footwork and power moves, plus drops and freezes: 25 named moves (4 toprock, 3 drops, 4 footwork, 11 power moves, 3 freezes) and five free-style takes (Figure~\ref{fig:moves}). Augmentation changes the body's orientation, so the data must span inverted orientations: per take, the median torso inclination (defined below) is 107--135 degrees for freezes and windmills but 163--170 degrees for headspins, nineties and drill spins. Three smartphones (iPhone 12 mini, 15 and 16; 4K; 1/500\,s shutter; fixed white balance) recorded simultaneously, placed rear-left, rear-right and front at heights of 1.0, 1.5 and 1.0\,m, about 4\,m from the centre; three is the minimum for a reference that excludes the input camera.

\noindent\textbf{Synchronization and calibration.} The stored videos run at 30--60\,fps although all cameras were set to 60\,fps, so we use each frame's timestamp rather than a fixed rate. A hand clap starts each recording, and per take the offset to the first camera is found by cross-correlating audio envelopes (5\,ms resolution); drift within a take is not measured directly and is part of the held-out reprojection error below. Because the cameras moved during the session, the capture is split into six segments; for each, camera orientation and position are estimated from the dancer's wrists and ankles seen by all three cameras, the measured camera heights and floor contacts, with focal lengths shared across segments. Lens distortion is not modelled (pinhole cameras). A 1\,m tape not used for calibration measured 1.036\,m, a scale check rather than a 3D accuracy test.

\noindent\textbf{Reference 3D.} The 2D of the other two cameras is interpolated to the timestamps of the first camera. Only frames in which the dancer is seen by at least two cameras are used; sequences are split where this fails for more than 0.3\,s. Each joint is triangulated from cameras where its confidence exceeds 0.3, and then, in 120-frame chunks overlapping by 20 frames, we minimize the sum of a confidence-weighted robust reprojection error, the deviation of bone lengths from the take median, and joint acceleration. The result is interpolated onto a 25\,fps grid.

\noindent\textbf{Two references.} \emph{GT-3} uses all three cameras including the input camera; \emph{GT-2} triangulates and optimizes with only the two cameras other than the input camera (about half the frames and one eighth of the inversions). GT-3 contains the same detected 2D as the input, so input errors can partly enter it. GT-2 does not use the input 2D but is not fully independent, because calibration also uses the input camera. We therefore make claims only when both references agree. A frame is scored if the reference has at least 15 directly triangulated joints and the input 2D at least 12 joints with confidence above 0.3, the same frames for all conditions: 59,453 frames for GT-3 (7,710 inverted; 28 takes with inversions) and 28,697 for GT-2 (954 inverted). \textbf{Inversion} means that the nose is below both ankles in the reference (camera vertical axis; the same definition is used for training data); all other scored frames, including footwork close to the floor, are \emph{non-inverted}. Torso inclination is the angle between the pelvis-to-thorax direction and the camera's up direction (0 degrees upright, 180 degrees fully inverted).

\noindent\textbf{Reference quality.} Projecting GT-2 into the unused camera gives a median error of 36.6 pixels on inversions, about 47\,mm at the capture distance; this is a 2D reprojection error, not a direct 3D error. GT-2 and GT-3 agree on whether each joint is in front of or behind the pelvis for 97.7\% of joints. On the 951 frames inverted in both, they differ by a median of 27.8\,mm per joint (0.051 body units; 90th percentile 59\,mm), and the five upside-down augmentations reduce error on these frames by 33.9--43.1\% with GT-3 and 30.6--39.5\% with GT-2, so the GT-3 and GT-2 results of Table~\ref{tab:main} differ mostly in which frames are scored. The references share two cameras, the detector, synchronization and smoothing, so their difference does not bound the shared error. An author inspected the reference in a 3D viewer without a predefined criterion before the evaluation, which led to the bone-length and smoothness terms above, and found one unresolved case: in a 1.7\,s chair freeze, one leg is not seen correctly by any camera. Excluding it together with 32 intervals flagged before evaluation by the held-out-camera check (projection error above 60 pixels, or GT-2 and GT-3 more than 100\,mm apart, for three or more frames) changes the five reductions by at most 0.5 points with GT-3 and 1.6 points with GT-2.

\noindent\textbf{Sensitivity of the reference.} To probe errors shared by both references, we rebuilt GT-3 for the 28 takes with inversions with the second and third cameras shifted in opposite directions by 17 or 33\,ms, or with the acceleration term halved or doubled (settings fixed before rescoring), and rescored the stored predictions. The shifts move the reference by a median of 17--29\,mm per joint and the smoothing changes by 6.5--8.5\,mm. In all settings the main effects remain: the five reductions change by at most 2.1 points, front/back accuracy by at most 0.9 points, and the disadvantage at 160 degrees or more (Section~\ref{sec:tilt}) by at most 4.8 points.

\noindent\textbf{Ethics and release.} Both dancers gave informed consent before capture. The ethics committee of the Graduate School of Artificial Intelligence and Science, Rikkyo University, then reviewed and approved the use of the data (approval RAIER-2610-001, 23 October 2026), after which both dancers again gave written consent, including to the release of their joint data. Reference 3D, detected 2D, camera parameters, evaluation code and the capture and calibration protocol are released for non-commercial research (CC BY-NC 4.0) at \url{https://github.com/RyoSakuma-Sally/breaking-into-3d}. Face-revealing video will not be released, so the data support evaluating lifting from detected 2D but not re-evaluating 2D detectors.

\subsection{2D Input}
\label{sec:2d}
\noindent Input 2D is detected in each camera's video by a general-purpose estimator without removing per-joint outliers: rtmlib Body (performance mode), i.e., YOLOX-x \cite{ge2021yolox} person detection trained on Human-Art \cite{ju2023humanart}, which includes acrobatics and dance, and RTMPose-x \cite{jiang2023rtmpose} at 384$\times$288. To reduce failures on inversions, the image is also processed rotated by 180 degrees, and for each joint the more confident of the two results is kept. Frames with fewer than 12 joints above 0.3 confidence are linearly interpolated from neighbouring usable frames within the same 243-frame segment. This decision uses only the input camera's 2D, never the reference, so the same input can be produced in real monocular use. Within segments containing scored frames, 4.4\% of frames are interpolated for the GT-3 set and 4.1\% for the GT-2 set.

\section{\uppercase{Experimental Setup}}
\label{sec:setup}
\begin{table*}[t]
\caption{Results on the real inverted-pose data (mean of three training runs; detected 2D input). Error is root-aligned MPJPE in body-size units ($\downarrow$); front/back is the share of joints whose depth order relative to the pelvis is correct (\%, $\uparrow$). GT-3: 7,710 inverted and 51,743 non-inverted frames; GT-2: 954 and 27,743.}\label{tab:main}
\centering\small
\begin{tabular*}{\textwidth}{@{\extracolsep{\fill}}lcccccc@{}}
\toprule
 & \multicolumn{3}{c}{GT-3} & \multicolumn{3}{c}{GT-2} \\
\cmidrule(lr){2-4}\cmidrule(lr){5-7}
Augmentation & Inv.\ error & Inv.\ front/back & Non-inv.\ error & Inv.\ error & Inv.\ front/back & Non-inv.\ error \\
\midrule
\NoAug{} & 0.393 & 61.5 & 0.170 & 0.423 & 57.0 & 0.154 \\
\midrule
\HFlip{} & 0.389 & 61.5 & 0.170 & 0.417 & 57.1 & 0.154 \\
\VFlip{} & 0.275 & 79.2 & 0.171 & 0.267 & 79.4 & 0.154 \\
\midrule
\InPlaneRot{} & 0.271 & 79.4 & 0.171 & 0.256 & 81.8 & 0.154 \\
\RotCont{} & 0.261 & 80.6 & 0.167 & 0.264 & 80.9 & 0.152 \\
\midrule
\ReprojHalf{} & 0.265 & 80.3 & 0.171 & 0.262 & 79.6 & 0.154 \\
\RotReproj{} & 0.287 & 77.0 & 0.184 & 0.294 & 73.1 & 0.160 \\
\bottomrule
\end{tabular*}
\end{table*}

\noindent\textbf{Model and training.} We use MotionBERT \cite{zhu2023motionbert}, a representative temporal lifter that is widely used as a baseline or teacher \cite{kapon2024mas,li2025mvlift,mann2026videomdm}, fine-tuned from its Human3.6M weights with 81-frame windows, the length of the AthletePose3D benchmark \cite{athletepose3d2025}, because AthletePose3D sequences are mostly too short for the official 243-frame windows. The 17 COCO keypoints are mapped to the 17 Human3.6M joints as in the official code, for both 2D and reference 3D. Training and evaluation use 25\,fps, below our slowest camera. At test time each 243-frame segment is split into three non-overlapping 81-frame windows; frames of the last segment that overlap the previous one are not scored. Of the 76,251 windows, 11,437 (15\%) are held out at random for monitoring only, with the same split for all conditions and seeds, leaving 64,814 for training; the held-out windows are used neither for model selection nor for reporting. All conditions use 18,750 updates (AdamW, weight decay 0.01, batch 4, learning rate $10^{-5}$, cosine decay), about 1.2 passes over the training windows. Each condition is trained with seeds 0, 1 and 2; a seed fixes the order of training windows, identical across conditions. The loss is the sum of MPJPE, velocity error and a bone-length consistency term. We evaluate the final weights without test-time flipping.

\noindent\textbf{Metrics.} We report root-aligned MPJPE in body units and \emph{front/back accuracy}, the share of the 16 non-pelvis joints whose depth relative to the pelvis has the correct sign \cite{ronchi2018relative}, separately for inverted and non-inverted frames, averaged over scored frames. Chance is 50\%. Joints at nearly the same depth as the pelvis may flip within the reference error; excluding joints closer than 0.1 body units in depth to the pelvis raises accuracy for all conditions and enlarges the gains of the upside-down augmentations (17.8--21.9 points with GT-3 and 19.8--28.5 with GT-2), so the conclusions do not change.

\noindent\textbf{Statistical protocol.} Intervals are 95\% intervals from a take-level bootstrap of the three-seed mean, in which the three input cameras of a take are resampled together (4,000 resamples). They reflect take sampling only, not between-dancer or training variability; an interval containing zero does not establish equivalence. \RotCont{} and \ReprojHalf{} were trained after the other conditions had been evaluated, to examine the weakness of \RotReproj{} on nearly upside-down poses found in an exploratory analysis. The torso-inclination bins (90--135, 135--160 and 160 degrees or more), which separate oblique from nearly upside-down inversions, were defined in an earlier exploratory analysis and not changed afterwards.

\section{\uppercase{Results}}
\label{sec:results}

\subsection{Upside-Down Augmentation Helps on Breaking Inversions}
\label{sec:main}
\noindent With \NoAug{}, front/back accuracy on inversions is only 61.5\% with GT-3: over a third of inverted joints lie on the wrong side of the pelvis in depth. All five upside-down augmentations reduce inverted error by 26.9--33.6\% with GT-3 and 30.5--39.4\% with GT-2, and raise front/back accuracy by 15.5--19.0 and 16.1--24.7 points (Table~\ref{tab:main}). \RotReproj{} gains least, and even its intervals exclude zero: its error changes by $-32.3$ to $-19.8$\% with GT-3 and $-36.7$ to $-22.1$\% with GT-2, and its front/back accuracy by $+11.3$ to $+18.9$ and $+9.8$ to $+22.5$ points. The control \HFlip{} changes error by about 1\% and front/back accuracy by at most 0.1 points: only augmentations that create inversions help on inversions. In body units, error falls by 0.11--0.13 with GT-3 and 0.13--0.17 with GT-2; the median difference between the two references on the frames inverted in both is 0.051, but neither this nor the held-out reprojection error bounds the error shared by both references (Section~\ref{sec:data}).

The answer is robust. The five reductions have the same sign for all three seeds with both references. Weighting takes equally, using takes with at least 20 scored inverted frames, gives 21.7--28.4\% with GT-3 and 25.9--34.9\% with GT-2, all intervals excluding zero. Leaving out any single take keeps 24.0--34.6\% with GT-3 and 26.8--41.1\% with GT-2; each input camera gives 23--38\% with GT-3; and training for 30 epochs, with a sequence-level split, gives the same answer. Split by dancer, the five reductions (26--36\% with GT-3) and the ineffectiveness of \HFlip{} have the same sign for both. These numbers concern two dancers: 95\% of the scored inverted frames with GT-3 come from one of them, and of the 954 GT-2 inverted frames, 906 are from that dancer and 48 from the other.

\subsection{The Way of Inverting Matters Mainly near Full Inversion}
\label{sec:tilt}
\label{sec:trunk}
\noindent Overall, the five differ little (inverted error 0.261--0.287 with GT-3). The lowest error belongs to \RotCont{} with GT-3 but to \InPlaneRot{} with GT-2, so neither is consistently better. Of the ten pairwise comparisons, only three exclude zero in the same direction with both references (exploratory): \RotCont{} and \ReprojHalf{} beat \RotReproj{} by 8--11\%, and \VFlip{} is 2--4\% worse than \InPlaneRot{}. The smallest difference this evaluation can resolve, 2.8 bootstrap standard deviations, about a two-sided 5\% test with 80\% power, is about 6--11\% for comparisons involving \RotReproj{} and 2--7\% otherwise; smaller differences are unresolved, not absent. \VFlip{} and \ReprojHalf{} share the same 3D shape and differ in whether the 2D is a camera-consistent view; \ReprojHalf{} is better by 3.9\% with GT-3 and 1.9\% with GT-2, but only GT-3 resolves it.

\begin{figure*}[t]
  \centering
  \includegraphics[width=0.94\textwidth]{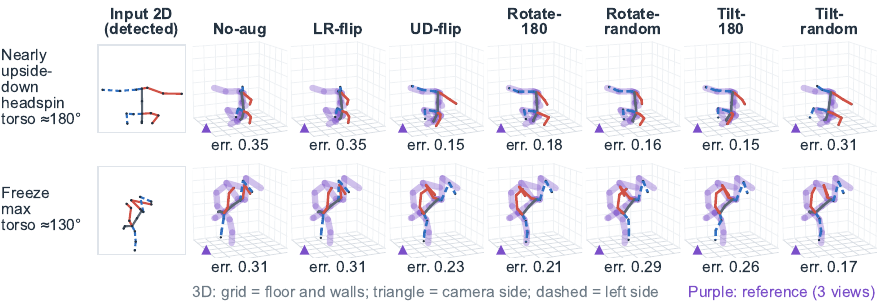}
  \caption{The same real inversions lifted under all seven conditions (seed 0; detected 2D input). Left: input 2D; others: 3D (grid: floor and walls; triangle: camera side; dashed lines: left side) overlaid on the reference (purple), with the error of the frame in body units. Top: in the power-move take and camera with the most scored frames at 160 degrees or more, the scored inverted frame closest to 180 degrees; bottom: a freeze frame chosen by an author. Single frames illustrate; Sections~\ref{sec:main}--\ref{sec:discussion} give averages.}
  \label{fig:examples}
\end{figure*}

On nearly upside-down poses (torso inclination of 160 degrees or more; exploratory), the way matters: \RotReproj{} is 26.6\% worse than \InPlaneRot{} with GT-3 (interval $+11.9$ to $+39.3$\%) and 30.0\% worse with GT-2 ($+21.6$ to $+40.0$\%). Spreading angles is not the cause in itself: \RotCont{} is about 20\% better than \RotReproj{} there and close to \InPlaneRot{}, and \ReprojHalf{}, also a tilt but fixed at 180 degrees, is 16\% better than \RotReproj{} with both references. The weakness appears only when tilts toward or away from the camera are spread over angles. Figure~\ref{fig:examples} shows a nearly upside-down frame under all conditions.

Non-inverted poses also separate them. In the main training setting, \RotReproj{} increases non-inverted error by 7.8\% with GT-3 and 3.9\% with GT-2, whereas the other upside-down augmentations and \HFlip{} hardly change it; with 30-epoch training this cost is reproduced with GT-3 (7.2\%) but not with GT-2 ($-1.0$\%).

\subsection{AIST++ Inversions Do Not Represent Breaking Inversions}
\label{sec:disagree}
\begin{table}[t]
\caption{The same model evaluated on AIST++ breaking and on our inverted data (Base: trained only on AthletePose3D figure skating; inverted frames; mean of three runs). Both sets use the same 3D inversion definition. AIST++: breaking sequences after its official exclusions only (1,890 inverted frames), projected 2D input; ours: detected 2D input. Rot.\ 180\textdegree: \InPlaneRot{}; Tilt 0\textdegree/rand.: tilted by 0 degrees/\RotReproj{}; F/B: front/back accuracy (\%).}\label{tab:disagree}
\centering\small\setlength{\tabcolsep}{2.5pt}
\begin{tabular}{@{}lcccccc@{}}
\toprule
 & \multicolumn{2}{c}{AIST++} & \multicolumn{2}{c}{Ours GT-3} & \multicolumn{2}{c}{Ours GT-2} \\
\cmidrule(lr){2-3}\cmidrule(lr){4-5}\cmidrule(lr){6-7}
Aug. & Err. & F/B & Err. & F/B & Err. & F/B \\
\midrule
None & 0.423 & 73.5 & 0.439 & 53.8 & 0.462 & 50.5 \\
UD flip & 0.444 & 68.4 & 0.336 & 70.6 & 0.334 & 71.2 \\
Rot.\ 180\textdegree & 0.441 & 68.8 & 0.329 & 71.7 & 0.324 & 72.0 \\
Tilt 0\textdegree & 0.424 & 73.2 & 0.443 & 53.2 & 0.465 & 49.8 \\
Tilt rand. & 0.407 & 73.8 & 0.329 & 72.9 & 0.336 & 70.6 \\
\bottomrule
\end{tabular}
\end{table}

\noindent A base model trained only on AthletePose3D figure skating does not see AIST++ in training and can therefore be evaluated on AIST++ breaking (Table~\ref{tab:disagree}). On AIST++, \VFlip{} lowers front/back accuracy relative to \NoAug{} by 5.1 points and \InPlaneRot{} by 4.7 points, while \RotReproj{} leaves it almost unchanged ($+0.3$). On our data, the same model's \VFlip{} raises accuracy by 17--21 points. On non-inverted frames the two sets agree (error changes within 3\% for \VFlip{} and \InPlaneRot{}); they disagree only on inversions. Projected input, used for AIST++, does not explain this: with projections of the reference as our input, \NoAug{} accuracy changed by only 0.9 points and \VFlip{} still gained 17.7 points with GT-3. After its official exclusions, AIST++ breaking contains 1,890 inverted frames, about 11~s, 57\% of them from one dancer in one sequence. An author inspected all of them: they are brief moves such as cartwheels, handstands and swipes, with one air flare, one Virgin flare and one windmill rotation and no headspins, drill spins or Thomas flares, whereas 80\% of our inverted frames are power moves. With a sequence-level bootstrap, the decrease for \VFlip{} excludes zero ($-5.1$ points, interval $-10.2$ to $-3.7$), persists without the dominant sequence ($-7.0$), and is $-4.3$ points on the 1,459 frames that pass our checks for broken skeletons (a limb more than 15\% off its sequence median, or a left--right limb-length ratio above 1.15 in the sequence). Because the two sets differ simultaneously in motion, people, cameras and how the reference was built, this comparison cannot isolate the cause; it shows that the inversions of AIST++ do not represent ours and can give a different verdict on an augmentation.

\subsection{Other Dancers: A Qualitative Check on BRACE}
\label{sec:brace}
\begin{table}[t]
\caption{Qualitative check on 40 further dancers from BRACE (one inverted interval each, selected from the input 2D only; first training run of each condition). At the middle frame, an author first judged from the original video whether the head, wrists and ankles are nearer to or farther from the camera than the pelvis (129 decidable ends), then judged each lifted 3D shown alone with its condition hidden. Agree: ends judged as in the video (\%). Better/worse: intervals in which the condition agrees on more/fewer ends than \NoAug{}.}\label{tab:brace}
\centering\small\setlength{\tabcolsep}{4pt}
\begin{tabular}{@{}lccc@{}}
\toprule
Aug. & Agree & Better & Worse \\
\midrule
\NoAug{} & 54.3 & -- & -- \\
\midrule
\HFlip{} & 53.5 & 2 & 4 \\
\VFlip{} & 72.1 & 21 & 7 \\
\midrule
\InPlaneRotS{} & 66.7 & 16 & 10 \\
\RotContS{} & 68.2 & 17 & 9 \\
\midrule
\ReprojHalfS{} & 69.8 & 20 & 11 \\
\RotReprojS{} & 67.4 & 15 & 4 \\
\bottomrule
\end{tabular}
\end{table}

\noindent To check whether the effect appears in the same direction for other dancers, we used BRACE \cite{moltisanti2022brace}, which provides 2D keypoints of breaking competitions but no 3D. From the input 2D alone, we listed intervals of at least 25 frames in which the nose is below both ankles in the image, excluding clips an author had seen lifted before, ordered the 63 dancers at random with a fixed seed, and drew one interval per dancer in a random order. At the middle frame, an author first judged from the original video whether the head, the two wrists and the two ankles, identified by their 2D keypoints, are nearer to or farther from the camera than the pelvis, or undecidable; this restricts the front/back criterion of Section~\ref{sec:setup} to body ends whose depth order is visible. If no end was decidable, the dancer's next interval was tried once; dancers were processed in order until 40 had a decidable interval. This took 41 dancers: one was skipped, and five used their second interval. The first training run of each condition then lifted the BRACE 2D (81-frame windows), and the author judged the 280 results one at a time in random order, in side view and with the condition hidden. The criterion was fixed beforehand: the effect points in the same direction if, for each of the five upside-down augmentations, the intervals on which it agrees with the video on more ends than \NoAug{} outnumber those on which it agrees on fewer. With 129 decidable ends, the criterion was met for all five (Table~\ref{tab:brace}): \NoAug{} and \HFlip{} agreed on 54.3\% and 53.5\% of ends, and the five on 66.7--72.1\%. The judge is an author, BRACE's 2D is not our detector's and mixes 25 and 29.97\,fps video, and without reference 3D the size of the effect cannot be measured; Table~\ref{tab:brace} and Table~\ref{tab:main} also use different measures.

\section{\uppercase{Discussion}}
\label{sec:discussion}

\noindent\textbf{Why do implausible samples help?} With \NoAug{}, over a third of inverted joints lie on the wrong side of the pelvis in depth; upside-down augmentation raises front/back accuracy to 77--81\% with GT-3, resolving much of the depth-order ambiguity of inverted bodies \cite{pavlakos2018ordinal}. Neither physical plausibility nor geometric exactness appears necessary: \VFlip{}, whose 2D is not a valid perspective view, is within 4\% of \ReprojHalf{}, which shares its 3D shape, and in-image rotation, which never changes how the body appears, gives observed errors similar to those of the camera-consistent 180-degree tilt (Table~\ref{tab:main}). Our interpretation, not tested here, is that what matters is that training covers inverted orientations in the image together with their depth order; the missing support and reversed gravity of these samples did not prevent the gains.

\begin{table}[t]
\caption{Inverted frames by move type (exploratory; each take labelled with its main move; GT-3; mean of three runs). Power moves: 22 takes, 6,155 frames; freezes: 6 takes, 1,555 frames. Error in body-size units; F/B: front/back accuracy (\%). $^{*}$Public H36M-fine-tuned model, single run.}\label{tab:movetype}
\centering\small\setlength{\tabcolsep}{4pt}
\begin{tabular}{@{}lcccc@{}}
\toprule
 & \multicolumn{2}{c}{Power moves} & \multicolumn{2}{c}{Freezes} \\
\cmidrule(lr){2-3}\cmidrule(lr){4-5}
Aug. & Err. & F/B & Err. & F/B \\
\midrule
No fine-tuning$^{*}$ & 0.466 & 50.9 & 0.394 & 57.8 \\
\NoAug{} & 0.404 & 60.1 & 0.348 & 67.0 \\
\HFlip{} & 0.400 & 60.1 & 0.345 & 67.2 \\
\VFlip{} & 0.275 & 79.5 & 0.278 & 78.0 \\
\InPlaneRotS{} & 0.270 & 79.7 & 0.275 & 78.4 \\
\RotContS{} & 0.258 & 81.0 & 0.273 & 78.7 \\
\ReprojHalfS{} & 0.265 & 80.5 & 0.263 & 79.3 \\
\RotReprojS{} & 0.294 & 76.2 & 0.262 & 80.2 \\
\bottomrule
\end{tabular}
\end{table}

\noindent\textbf{Which inversions?} By move type (Table~\ref{tab:movetype}; GT-3; exploratory), the five upside-down augmentations reduce inverted error by 27--36\% on power moves but by 20--25\% on freezes, which are oblique inversions. The weakness of \RotReproj{} on nearly upside-down poses coincides with its elevation distribution (Section~\ref{sec:produce}): more than half of the frames in its tilted windows are viewed with the body leaning strongly toward or away from the camera, which is rare in real inversions. Rotation axis, angle distribution, inversion frequency and elevation all change together among the five augmentations, so this cannot show that elevation causes the weakness; a control that changes only the elevation distribution, for example tilt angles drawn to match real elevations, would test it. The disadvantage remains when takes with at least 20 such frames are weighted equally (29.7\% with GT-3 and 34.3\% with GT-2), and per take it correlates with torso inclination ($r=0.73$ with GT-3 and $0.87$ with GT-2). On freezes, \RotReproj{} is instead 4.8\% better than \InPlaneRot{} (inverted error 0.262 against 0.275 with GT-3; 3.1\% with GT-2; both intervals include zero), and its cost on non-inverted poses comes mostly from footwork (19\% with GT-3 and 14\% with GT-2). In this setting, in-image rotation, at 180 degrees or random angles, or a tilt fixed at 180 degrees is the safer choice, but rankings may depend on the kinds of inversions in the evaluation data.

\noindent\textbf{Evaluation data for breaking.} The reversal on the brief inversions of AIST++ (Section~\ref{sec:disagree}) and the finding that augmented handstands are useless on a test set without inversions \cite{kim2024augdata} point the same way: augmentation for breaking should be judged on evaluation data rich in its sustained inversions, such as power moves.

\noindent\textbf{What this enables.} From detected 2D, upside-down augmentation brings inverted error from 0.393 to 0.261--0.287 body units with GT-3, but even the best is about 1.6 times the non-inverted error, so this is a first step. As it improves, ordinary breaking video can become a source of 3D for move analysis and for training motion generators, which now lack inversions; our data allow that progress to be measured.

\noindent\textbf{Beyond breaking.} Gymnastics, trampolining, parkour and falls also involve inverted or rotated bodies that everyday 3D data rarely contain. The augmentations need no data of the target motion, so they may transfer, and the protocol (three smartphones, detected 2D, a reference excluding the input camera) can be reused to check it; whether effects and rankings hold, for example for airborne rotations, is untested.

\noindent\textbf{Limitations.} (1) Two dancers and one location. The moves are standard vocabulary recorded several times, but 95\% of the scored inverted frames come from one dancer, and the bootstrap does not capture between-dancer variance; the check on 40 BRACE dancers is qualitative, judged by one author, and gives the direction but not the size of the effect. (2) The reference comes from smartphone triangulation with a scale error of a few percent; lens distortion is not modelled, synchronization residuals are not measured directly, sensitivity was tested only for GT-3 on inverted frames, and no comparison with motion capture or known geometry was made. With frames lacking usable 2D, 21\% of inverted frames with a reference (23\% for power moves) are not scored, so occluded, difficult inversions are under-represented and inverted error may be underestimated. (3) The detector degrades on inversions: wrist and ankle outliers are 1.5--2 times more frequent, and 2.1\% of frames in inverted windows have a neck-to-head length off by more than 50\%. Training 2D is projected with small Gaussian noise whereas test 2D is detected, and a noise model fitted to the detector's errors on inversions was not tried. With projected test input, inverted error drops by 8\% for \NoAug{} but by 20--24\% for upside-down augmentation with GT-3, and by 4\% against 4--8\% with GT-2, which suggests sensitivity to the 2D input. (4) All upside-down augmentations rotate upright poses and cannot create inversion-specific configurations such as bearing weight on the hands. (5) Only one lifter is tested, and no model fine-tuned with real inverted 3D data (Section~\ref{sec:traindata}) or mesh-recovery method was compared, so how far augmentation alone is from real data remains open.

\section{\uppercase{Conclusion}}
\label{sec:conclusion}

\noindent We asked three questions about upside-down augmentation, which produces implausible whole-body motion, using new multi-view breaking data with reference 3D from two dancers, 95\% of the scored inversions from one, and one lifter fine-tuned on AIST++ and AthletePose3D. Does it improve 3D lifting of real breaking inversions from detected 2D? In our setting, all five upside-down augmentations reduced inverted error by about 27--39\%, while a left--right flip did not, and a blinded qualitative check on 40 further dancers from BRACE pointed in the same direction. Does the way of inverting matter? In exploratory analyses, mainly on nearly upside-down poses, where spreading tilts toward or away from the camera was weaker; this coincides with the distribution of camera elevation relative to the body, a hypothesis for future testing. Can existing 3D data answer these questions for breaking? AIST++ alone did not suffice: on its brief inversions, with few power moves, the verdict on the upside-down flip reversed, so such augmentation should be chosen on real data rich in breaking inversions. Future work includes other lifters on the released data, a comparison with real inversion-rich 3D data, and augmentations that create inversion-specific body configurations.

\section*{\uppercase{Acknowledgements}}
\noindent We thank the two dancers who took part in the capture. \textbf{Use of AI tools.} Claude \cite{anthropic2026claude} was used to draft and revise text in all sections, to translate the manuscript from the authors' Japanese draft into English, and to write and check the analysis, evaluation and plotting code. ChatGPT \cite{openai2026chatgpt} was used for an internal mock review of the manuscript and an audit of the evaluation code. The authors reviewed all AI-assisted text and code; all reported numbers were produced by the authors' scripts and checked against their outputs, and no data, results or figures were generated by AI.

\bibliographystyle{apalike}
{\small
\bibliography{refs_eng}}

\begin{thebibliography}{}

\bibitem[{Anthropic}, 2026]{anthropic2026claude}
{Anthropic} (2026).
\newblock Claude.
\newblock Large language model, \url{https://www.anthropic.com/claude}.

\bibitem[Chen et~al., 2019]{chen2019unsupervised}
Chen, C.-H., Tyagi, A., Agrawal, A., Drover, D., MV, R., Stojanov, S., and Rehg, J.~M. (2019).
\newblock Unsupervised {3D} pose estimation with geometric self-supervision.
\newblock In {\em Proceedings of the IEEE/CVF Conference on Computer Vision and Pattern Recognition (CVPR)}.

\bibitem[Drolet-Roy et~al., 2026]{droletroy2026trampoline}
Drolet-Roy, L., Nogues, V., Chedal-Anglay, B., Gaudet, S., Charbonneau, E., Begon, M., and S{\'e}oud, L. (2026).
\newblock Human pose estimation in trampoline gymnastics: How to improve performance on extreme poses.
\newblock arXiv:2604.01322v2.

\bibitem[Drover et~al., 2018]{drover2018can}
Drover, D., MV, R., Chen, C.-H., Agrawal, A., Tyagi, A., and Huynh, C.~P. (2018).
\newblock Can {3D} pose be learned from {2D} projections alone?
\newblock In {\em Proceedings of the European Conference on Computer Vision Workshops (ECCVW)}, pages 78--94.

\bibitem[Fieraru, 2026]{fieraru2026fit3d}
Fieraru, M. (2026).
\newblock Hitting the gym with {Fit3D}: Benchmarking and improving monocular {3D} human reconstruction on extreme fitness motions.
\newblock {\em Journal of Imaging}, 12:311.

\bibitem[Ge et~al., 2021]{ge2021yolox}
Ge, Z., Liu, S., Wang, F., Li, Z., and Sun, J. (2021).
\newblock {YOLOX}: Exceeding {YOLO} series in 2021.
\newblock arXiv:2107.08430.

\bibitem[Gong et~al., 2021]{gong2021poseaug}
Gong, K., Zhang, J., and Feng, J. (2021).
\newblock {PoseAug}: A differentiable pose augmentation framework for {3D} human pose estimation.
\newblock In {\em Proceedings of the IEEE/CVF Conference on Computer Vision and Pattern Recognition (CVPR)}.

\bibitem[Huang et~al., 2022]{huang2022dhaug}
Huang, L., Liang, J., and Deng, W. (2022).
\newblock {DH-AUG}: {DH} forward kinematics model driven augmentation for {3D} human pose estimation.
\newblock In {\em Proceedings of the European Conference on Computer Vision (ECCV)}.

\bibitem[Ingwersen et~al., 2023]{ingwersen2023sportspose}
Ingwersen, C.~K., Mikkelstrup, C.~M., Jensen, J.~N., Hannemose, M.~R., and Dahl, A.~B. (2023).
\newblock {SportsPose} -- a dynamic {3D} sports pose dataset.
\newblock In {\em Proceedings of the IEEE/CVF Conference on Computer Vision and Pattern Recognition Workshops (CVPRW)}, pages 5219--5228.

\bibitem[Ionescu et~al., 2014]{ionescu2014human36m}
Ionescu, C., Papava, D., Olaru, V., and Sminchisescu, C. (2014).
\newblock {Human3.6M}: Large scale datasets and predictive methods for {3D} human sensing in natural environments.
\newblock {\em IEEE Transactions on Pattern Analysis and Machine Intelligence}, 36(7):1325--1339.

\bibitem[Jiang et~al., 2023]{jiang2023rtmpose}
Jiang, T., Lu, P., Zhang, L., Ma, N., Han, R., Lyu, C., Li, Y., and Chen, K. (2023).
\newblock {RTMPose}: Real-time multi-person pose estimation based on {MMPose}.
\newblock arXiv:2303.07399.

\bibitem[Ju et~al., 2023]{ju2023humanart}
Ju, X., Zeng, A., Wang, J., Xu, Q., and Zhang, L. (2023).
\newblock {Human-Art}: A versatile human-centric dataset bridging natural and artificial scenes.
\newblock In {\em Proceedings of the IEEE/CVF Conference on Computer Vision and Pattern Recognition (CVPR)}.

\bibitem[Kapon et~al., 2024]{kapon2024mas}
Kapon, R., Tevet, G., Cohen-Or, D., and Bermano, A.~H. (2024).
\newblock {MAS}: Multi-view ancestral sampling for {3D} motion generation using {2D} diffusion.
\newblock In {\em Proceedings of the IEEE/CVF Conference on Computer Vision and Pattern Recognition (CVPR)}.

\bibitem[Kaufmann et~al., 2023]{kaufmann2023emdb}
Kaufmann, M., Song, J., Guo, C., Shen, K., Jiang, T., Tang, C., Z{\'a}rate, J.~J., and Hilliges, O. (2023).
\newblock {EMDB}: The electromagnetic database of global {3D} human pose and shape in the wild.
\newblock In {\em Proceedings of the IEEE/CVF International Conference on Computer Vision (ICCV)}.

\bibitem[Kim, 2024]{kim2024augdata}
Kim, J. (2024).
\newblock {AugData} distillation for monocular {3D} human pose estimation.
\newblock In {\em Proceedings of the IEEE/CVF Conference on Computer Vision and Pattern Recognition Workshops (CVPRW)}, pages 7672--7681.

\bibitem[Li et~al., 2026]{li2026anylift}
Li, H., Yu, H., Li, J., Yu, H.-X., Adeli, E., Liu, C.~K., and Wu, J. (2026).
\newblock {AnyLift}: Scaling motion reconstruction from internet videos via {2D} diffusion.
\newblock arXiv:2604.17818.

\bibitem[Li et~al., 2022]{li2022yoga3d}
Li, J., Hu, H., Li, J., and Zhao, X. (2022).
\newblock {3D-Yoga}: A {3D} yoga dataset for visual-based hierarchical sports action analysis.
\newblock In {\em Proceedings of the Asian Conference on Computer Vision (ACCV)}, pages 434--450.

\bibitem[Li et~al., 2025]{li2025mvlift}
Li, J., Liu, C.~K., and Wu, J. (2025).
\newblock Lifting motion to the {3D} world via {2D} diffusion.
\newblock In {\em Proceedings of the IEEE/CVF Conference on Computer Vision and Pattern Recognition (CVPR)}.

\bibitem[Li et~al., 2021]{li2021aist}
Li, R., Yang, S., Ross, D.~A., and Kanazawa, A. (2021).
\newblock {AI} choreographer: Music conditioned {3D} dance generation with {AIST++}.
\newblock In {\em Proceedings of the IEEE/CVF International Conference on Computer Vision (ICCV)}.

\bibitem[Li et~al., 2020]{li2020evoskeleton}
Li, S., Ke, L., Pratama, K., Tai, Y.-W., Tang, C.-K., and Cheng, K.-T. (2020).
\newblock Cascaded deep monocular {3D} human pose estimation with evolutionary training data.
\newblock In {\em Proceedings of the IEEE/CVF Conference on Computer Vision and Pattern Recognition (CVPR)}.

\bibitem[Liao et~al., 2024]{liao2024hardmo}
Liao, J., Luo, C., Du, Y., Wang, Y., Yin, X., Zhang, M., Zhang, Z., and Peng, J. (2024).
\newblock {HardMo}: A large-scale hardcase dataset for motion capture.
\newblock In {\em Proceedings of the IEEE/CVF Conference on Computer Vision and Pattern Recognition (CVPR)}, pages 1629--1638.

\bibitem[Mahmood et~al., 2019]{mahmood2019amass}
Mahmood, N., Ghorbani, N., Troje, N.~F., Pons-Moll, G., and Black, M.~J. (2019).
\newblock {AMASS}: Archive of motion capture as surface shapes.
\newblock In {\em Proceedings of the IEEE/CVF International Conference on Computer Vision (ICCV)}.

\bibitem[Mann et~al., 2026]{mann2026videomdm}
Mann, A., Harari, G.~M., Keidar, M., and Litany, O. (2026).
\newblock {VideoMDM}: Towards {3D} human motion generation from {2D} supervision.
\newblock arXiv:2606.13364v1.

\bibitem[Martinez et~al., 2017]{martinez2017simple}
Martinez, J., Hossain, R., Romero, J., and Little, J.~J. (2017).
\newblock A simple yet effective baseline for {3D} human pose estimation.
\newblock In {\em Proceedings of the IEEE International Conference on Computer Vision (ICCV)}.

\bibitem[Melnyk et~al., 2026]{rotequiv2026}
Melnyk, P., Le, C., Waldmann, U., Forss{\'e}n, P.-E., and Wandt, B. (2026).
\newblock On the role of rotation equivariance in monocular {2D}-to-{3D} human pose lifting.
\newblock arXiv:2601.13913v4.

\bibitem[Moltisanti et~al., 2022]{moltisanti2022brace}
Moltisanti, D., Wu, J., Dai, B., and Loy, C.~C. (2022).
\newblock {BRACE}: The breakdancing competition dataset for dance motion synthesis.
\newblock In {\em Proceedings of the European Conference on Computer Vision (ECCV)}.

\bibitem[{OpenAI}, 2026]{openai2026chatgpt}
{OpenAI} (2026).
\newblock {ChatGPT}.
\newblock Large language model, \url{https://chatgpt.com}.

\bibitem[Pavlakos et~al., 2018]{pavlakos2018ordinal}
Pavlakos, G., Zhou, X., and Daniilidis, K. (2018).
\newblock Ordinal depth supervision for {3D} human pose estimation.
\newblock In {\em Proceedings of the IEEE Conference on Computer Vision and Pattern Recognition (CVPR)}.

\bibitem[Pavllo et~al., 2019]{pavllo2019videopose3d}
Pavllo, D., Feichtenhofer, C., Grangier, D., and Auli, M. (2019).
\newblock {3D} human pose estimation in video with temporal convolutions and semi-supervised training.
\newblock In {\em Proceedings of the IEEE/CVF Conference on Computer Vision and Pattern Recognition (CVPR)}.

\bibitem[Peng et~al., 2026]{peng2026hardmopp}
Peng, J., Shen, S., Li, Z., Liu, Y., and Zhu, Z. (2026).
\newblock {HardMo++}: A large-scale hard-case dataset for motion capture.
\newblock {\em Electronics}, 15:3870.

\bibitem[Purkrabek and Matas, 2024]{rareviews2023}
Purkrabek, M. and Matas, J. (2024).
\newblock Improving {2D} human pose estimation in rare camera views with synthetic data.
\newblock In {\em Proceedings of the IEEE International Conference on Automatic Face and Gesture Recognition (FG)}.

\bibitem[Ronchi et~al., 2018]{ronchi2018relative}
Ronchi, M.~R., Mac~Aodha, O., Eng, R., and Perona, P. (2018).
\newblock It's all relative: Monocular {3D} human pose estimation from weakly supervised data.
\newblock In {\em Proceedings of the British Machine Vision Conference (BMVC)}.

\bibitem[Tripathi et~al., 2023]{tripathi2023ipman}
Tripathi, S., M{\"u}ller, L., Huang, C.-H.~P., Taheri, O., Black, M.~J., and Tzionas, D. (2023).
\newblock {3D} human pose estimation via intuitive physics.
\newblock In {\em Proceedings of the IEEE/CVF Conference on Computer Vision and Pattern Recognition (CVPR)}.

\bibitem[Wandt et~al., 2022]{wandt2022elepose}
Wandt, B., Little, J.~J., and Rhodin, H. (2022).
\newblock {ElePose}: Unsupervised {3D} human pose estimation by predicting camera elevation and learning normalizing flows on {2D} poses.
\newblock In {\em Proceedings of the IEEE/CVF Conference on Computer Vision and Pattern Recognition (CVPR)}, pages 6635--6645.

\bibitem[Wang et~al., 2020]{wang2020viewpoint}
Wang, Z., Shin, D., and Fowlkes, C.~C. (2020).
\newblock Predicting camera viewpoint improves cross-dataset generalization for {3D} human pose estimation.
\newblock In {\em Proceedings of the European Conference on Computer Vision Workshops (ECCVW)}, pages 523--540.

\bibitem[Yeung et~al., 2025]{athletepose3d2025}
Yeung, C., Suzuki, T., Tanaka, R., Yin, Z., and Fujii, K. (2025).
\newblock {AthletePose3D}: A benchmark dataset for {3D} human pose estimation and kinematic validation in athletic movements.
\newblock In {\em Proceedings of the IEEE/CVF Conference on Computer Vision and Pattern Recognition Workshops (CVPRW)}, pages 5944--5955.

\bibitem[Zhang et~al., 2025]{zhang2025motionxpp}
Zhang, Y., Lin, J., Zeng, A., Wu, G., Lu, S., Fu, Y., Cai, Y., Zhang, R., Wang, H., and Zhang, L. (2025).
\newblock {Motion-X++}: A large-scale multimodal {3D} whole-body human motion dataset.
\newblock arXiv:2501.05098.

\bibitem[Zhu et~al., 2023]{zhu2023motionbert}
Zhu, W., Ma, X., Liu, Z., Liu, L., Wu, W., and Wang, Y. (2023).
\newblock {MotionBERT}: A unified perspective on learning human motion representations.
\newblock In {\em Proceedings of the IEEE/CVF International Conference on Computer Vision (ICCV)}.

\end{thebibliography}

\end{document}